\documentclass[lettersize,journal]{IEEEtran}

\IEEEoverridecommandlockouts
\usepackage{cite}
\usepackage{multirow}
\usepackage{amsmath}
\usepackage{amssymb}

\usepackage{amsthm}

\newtheorem{lemma}{Lemma}

\usepackage{graphicx}
\usepackage{booktabs}

\title{
Kinematic Spectral Preview: Compact Curvature Encoding for Learning-Based Path Tracking in Automated Driving
}

\author{Xinyu~Wang,~\IEEEmembership{Student~Member,~IEEE,}
        Bingli~Zhang,
        Zhihao~Lin,
        Dezong~Zhao,~\IEEEmembership{Senior~Member,~IEEE,}
        Yafei~Wang,~\IEEEmembership{Member,~IEEE,}
        and~Chongfeng~Wei,~\IEEEmembership{Senior~Member,~IEEE}
\thanks{This work has been submitted to the IEEE for possible publication. Copyright may be transferred without notice, after which this version may no longer be accessible.}
\thanks{This work was supported by the Anhui Provincial Major Science and Technology Project under Grant 202423e12050001 and the Anhui Provincial Science and Technology Innovation Tackling Program under Grant 202523f12050010. (Corresponding authors: Bingli Zhang and Chongfeng Wei.)}
\thanks{Xinyu Wang and Bingli Zhang are with Hefei University of Technology, Hefei 230009, China (e-mail: zhangbingli@hfut.edu.cn). Xinyu Wang, Dezong Zhao, and Chongfeng Wei are with the University of Glasgow, Glasgow G12 8QQ, U.K. (e-mail: Chongfeng.Wei@glasgow.ac.uk). Zhihao Lin is with The University of Osaka, Osaka 565-0871, Japan. Yafei Wang is with Shanghai Jiao Tong University, Shanghai 200240, China.}}

\usepackage[hidelinks]{hyperref}

\begin{document}

\maketitle

\begin{abstract}
Path-tracking errors concentrate where a curve begins, because the steering must start before the curve is reached. Learning-based controllers observe the road ahead as uniformly spaced curvature samples over a fixed-length window, which matches neither where nor when the steering has to act. Consequently, the steering starts late, and a window chosen for one speed may not suit another. This paper proposes the kinematic spectral preview (KSP), a curvature encoding that enables a learned controller to steer at the right time, track sharp curves accurately, and operate across speeds without retuning. The KSP defines the preview window by travel time rather than distance, concentrates its samples near the vehicle, and compresses them into five coefficients describing where the curve starts and how sharp it is. A reinforcement learning policy maps these coefficients to a steering command, and a control-barrier-function filter prevents collisions while preserving the learned steering. In simulation, the KSP lowers the lateral RMS error by 24\% relative to the best conventional encoding, and the filtered policy avoids all collisions. The proposed method has been validated on a full-scale drive-by-wire vehicle, where it lowers the lateral RMS error by 15--43\% relative to the onboard model predictive controller.
\end{abstract}


\section{Introduction}
\label{sec:introduction}

\begin{figure}[!t]
\centering
\includegraphics[width=\linewidth]{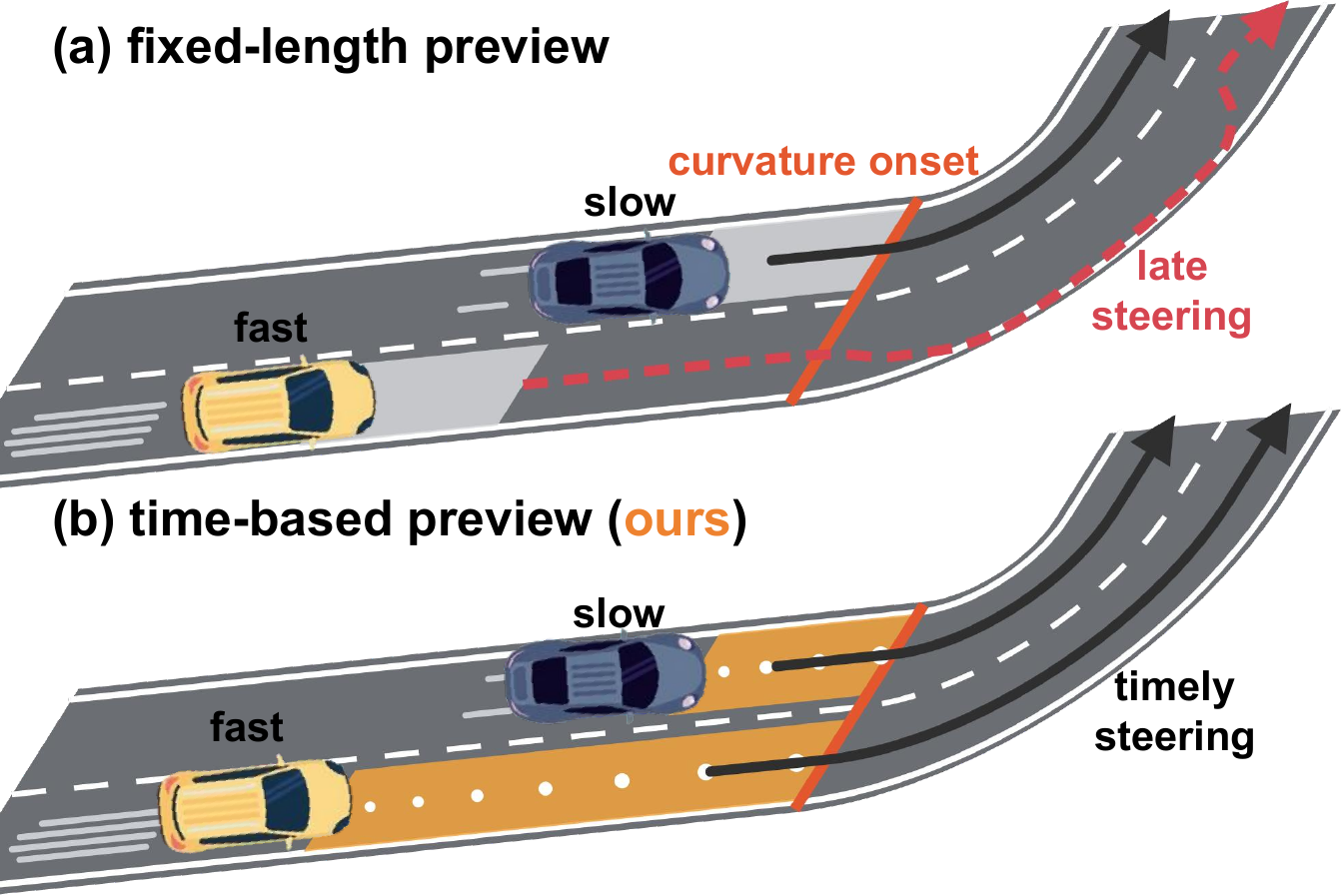}
\caption{Problem illustration. (a)~With a fixed-length window, the fast vehicle sees the curvature onset later than the slow one and steers late. (b)~The kinematic spectral preview (KSP) scales its window with the speed, so both vehicles see the onset equally early, and places its sampling nodes densely near the vehicle.}
\label{fig:problem}
\end{figure}

Automated mobility services such as campus shuttles and last-mile delivery vehicles follow reference paths supplied by a map or a planning layer~\cite{lin2026dynamic}, and the roads they serve are rarely smooth: such a path joins circular arcs, right-angle corners, S-shaped sections, and U-turns, and the curvature at the joints changes within a few meters~\cite{Li2023_Clothoid}. On such paths, the tracking error is largest where the curvature changes abruptly. Because the steering has to start before the vehicle reaches a corner, a controller that reacts only to its current error enters the corner late, overshoots, and needs the following segment to recover~\cite{Stano2023_MPCReview}. On narrow roads, this error decides whether the vehicle stays within its lane. This paper studies how the road ahead should be presented to a learned tracking controller so that it steers at the right time, as illustrated in Fig.~\ref{fig:problem}.

\begin{figure*}[t]
    \centering
    \includegraphics[width=0.96\textwidth]{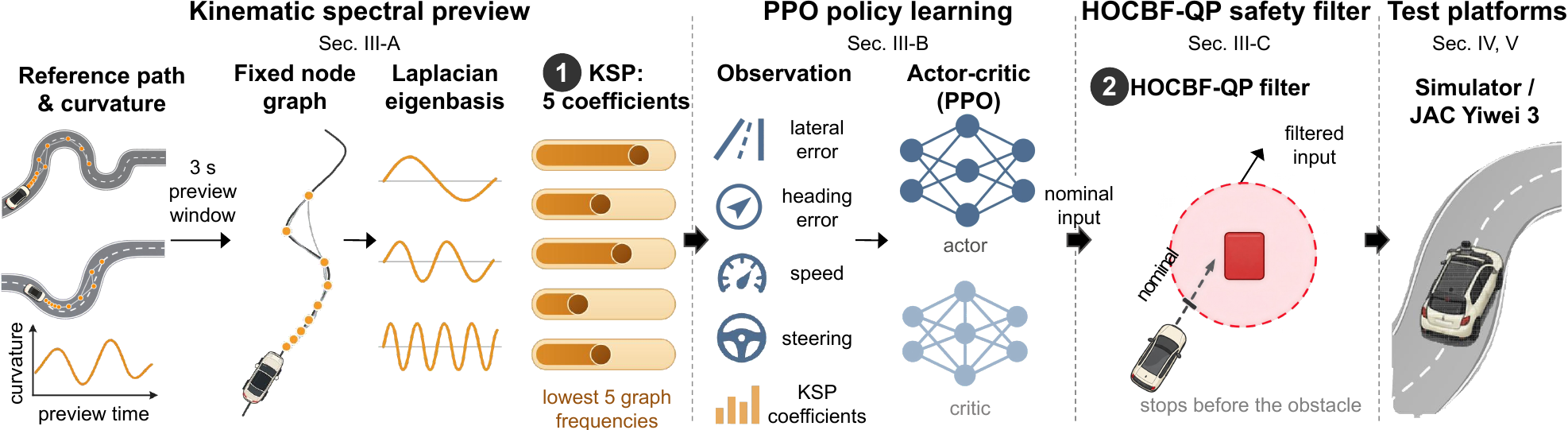}
    \caption{Overview of the proposed controller. Left: the KSP encodes the previewed curvature, sampled densely near the vehicle, by five graph Fourier coefficients. Center: the proximal policy optimization (PPO) policy maps the observation to the steering rate. Right: the high-order control barrier function (HOCBF) safety filter adjusts the command while keeping the learned steering as far as possible. The test-platform block stands for either the single-track simulator or the JAC Yiwei 3 test vehicle. The circled numbers 1 and 2 mark the components behind the first two contributions.}
    \label{fig:intro}
\end{figure*}

Conventional controllers address anticipation through a preview. Pure Pursuit and Stanley steer toward a look-ahead point whose choice governs their accuracy on sharp geometry~\cite{Coulter1992_PurePursuit, Thrun2006_Stanley, Kim2024_PPLookahead}. Model predictive control (MPC) optimizes the steering over a horizon under constraints and is the standard model-based solution for path tracking~\cite{Stano2023_MPCReview, Cheng2021_MPCPIE, Wu2024_LearningRobustMPC, Shi2026_MPCGuidedPolicy, Xu2024_ParallelNMPC}, with the horizon or look-ahead scheduled with speed or curvature~\cite{Guan2024_SpeedAdaptiveMPC}, and preview control feeds the upcoming road directly into the control law~\cite{Xu2020_PreviewTracking, Cai2023_RobustPreview}. In these controllers, the preview enters as a look-ahead distance or a horizon of fixed length, and the geometry inside it is consumed by a model whose accuracy degrades where the curvature jumps.

Reinforcement learning (RL) removes the need for an accurate vehicle model, and RL path-tracking controllers have been reported both as policies that output the steering directly~\cite{Liu2024_RLHighSpeed, Ma2024_GameRHRL} and as hybrids in which a policy tunes a geometric controller, such as the look-ahead distance of Pure Pursuit~\cite{Shan2020_RLPathTracking, Han2025_HybridPPDRL}. Several of them add a preview of the road to the observation, either as raw curvature samples or through a preview model whose parameters the policy tunes~\cite{Xia2025_RLPreview, Feng2025_RLMPCPreview}. How such a sampled preview should be represented has received little attention, and current representations have two shortcomings. The first is uniform sampling. A uniformly sampled window spends most of its samples on the far field, which the steering cannot act on yet, whereas studies of human steering show that the near road sets the lane position and the far road only anticipates the curve~\cite{Land1995_RoadGuideSteering, Salvucci2004_TwoPointSteering}. The second is the window length. A window of fixed length in meters covers different time intervals at different speeds. Consequently, a length sufficient for a slow-moving vehicle may fail to capture the full curve for a faster one, as shown in Fig.~\ref{fig:problem}(a), requiring the window length to be adapted to the operating speed~\cite{Kim2024_PPLookahead, Guan2024_SpeedAdaptiveMPC}. In both cases, the observation does not tell the policy how much time remains before the curve, so the policy must infer when to steer.

Besides the preview representation, safety is a further obstacle to deploying a learned tracking policy on a vehicle. Penalty-based and Lagrangian constrained RL act during training, so they discourage unsafe actions without ruling them out~\cite{Ray2019_Benchmarking}. Control barrier functions (CBFs) act at execution time instead: a quadratic program (QP) changes the learned action as little as possible while keeping a safe set forward invariant, which gives a guarantee with respect to the model the filter uses~\cite{Ames2019_CBFQP, Xiao2021_HOCBF, Cheng2019_SafeRL, Emam2025_RobustCBFSafeRL}, and barrier-based or otherwise constrained safety mechanisms have been built into learning-based and predictive driving controllers~\cite{Wabersich2023_PredictiveCBF, Han2024_BarrierPathTracking, Song2026_HOCBFRLMPC, Hu2026_SafetySteering, Tearle2021_PredictiveSafetyFilter, Hu2023_SafeRLTracking}. A closely related design is a CBF governor on a learned Koopman model, which keeps a vehicle within its lateral-stability envelope by adjusting the steering and torque commands~\cite{Chen2024_KoopmanGovernor}. Placing such a filter behind a tracking policy raises two issues. If the filter resolves a conflict by changing the steering, it undoes the tracking that the policy has learned. If its margin protects only a reference point, other parts of the vehicle body can still hit the obstacle. The proposed filter therefore prefers braking and keeps the learned steering as long as braking suffices. Its margin is computed from the vehicle footprint, so that no part of the body can touch an obstacle.

The kinematic spectral preview (KSP) proposed in this paper encodes the curvature of the road ahead as the input of a learned lateral controller. The previewed curvature is treated as a signal on a graph whose nodes are the points that the vehicle will reach within a fixed time at its current speed, placed densely near the vehicle and sparsely far ahead. The eigenvectors of the graph Laplacian are the graph Fourier modes, ordered from the smoothest to the most oscillatory along the path. Keeping the few smoothest modes retains the overall shape of the curvature and discards sampling noise~\cite{Shuman2013_GSP, Sandryhaila2013_DSPG}. The preview is measured in seconds for the same reason that car following defines the gap by time headway rather than distance, as shown in Fig.~\ref{fig:problem}(b). A proximal policy optimization (PPO) policy maps the KSP to the steering rate, a speed controller shared by all compared methods supplies the acceleration, and the high-order CBF filter acts on both inputs, as shown in Fig.~\ref{fig:intro}.

The contributions of this paper are as follows.
\begin{enumerate}
    \item A time-based curvature preview is proposed, which samples the path densely where the steering has to act and represents the samples by a few low-frequency graph Fourier coefficients. The resulting compact input captures where the curvature changes, and one setting serves all speeds without retuning the window.

    \item A tracking-preserving safety filter is designed, which satisfies the obstacle constraint while keeping the learned steering as far as possible, so that the vehicle stays on the reference path. Its margin covers the vehicle body to avoid collisions, and its safe set is proved forward invariant for the design model.

    \item The controller is implemented in real time on a full-scale drive-by-wire vehicle. The policy is trained only in simulation and tracks campus routes with sharp turns accurately and smoothly on the vehicle.
\end{enumerate}

The rest of this paper is organized as follows. Section~\ref{sec:problem_formulation} formulates the problem, Section~\ref{sec:method} presents the method, Sections~\ref{sec:simulation} and~\ref{sec:realworld} report the simulation and road experiments, and Section~\ref{sec:conclusion} concludes the paper.

\section{Problem Formulation}
\label{sec:problem_formulation}

The vehicle tracks a reference path and keeps a prescribed distance from static obstacles. Its state $\mathbf{x}$, input $\mathbf{u}$, and the kinematic bicycle model~\cite{Kong2015_KinematicMPC} used for control design are
\begin{equation}
\label{eq:kinematics_combined}
\begin{aligned}
\mathbf{x} &= \left[p_x,\ p_y,\ \psi,\ v,\ \delta\right]^\top \in \mathbb{R}^5, \\
\mathbf{u} &= \left[a,\ \omega\right]^\top \in \mathcal{U}, \\
\dot{\mathbf{x}} &= \left[ v\cos\psi,\ v\sin\psi,\ \tfrac{v}{L}\tan\delta,\ a,\ \omega \right]^\top,
\end{aligned}
\end{equation}
where $p_x$ and $p_y$ are the coordinates of the reference point, taken at the center of gravity, $\psi$ is the heading, $v$ the speed, $\delta$ the front steering angle, $a$ the longitudinal acceleration, $\omega$ the steering rate, and $L$ the wheelbase. The set $\mathcal{U}$ of admissible inputs limits the acceleration to $[a_{\min}, a_{\max}]$ and the steering rate to $[-\omega_{\max}, \omega_{\max}]$, with the vehicle limits in Table~\ref{tab:vehicle_params}.

The reference path is parameterized by its arc length $s$, and its curvature $\kappa_{\mathrm{r}}(s)$ is the quantity that the preview encodes. Tracking is measured by the lateral offset $d$ and the heading error $\psi_{\mathrm{e}}$ in the Frenet frame of the path,
\begin{align}
\label{eq:frenet_error}
d(t) &= \mathbf{n}_{\mathrm{r}}(s(t))^\top \left( \mathbf{p}(t) - \mathbf{r}(s(t)) \right), \\
\psi_{\mathrm{e}}(t) &= \psi(t) - \psi_{\mathrm{r}}(s(t)), \nonumber
\end{align}
where $\mathbf{p} = [p_x, p_y]^\top$ is the position of the reference point, $s(t)$ is the arc length of the path point $\mathbf{r}(s)$ closest to it, $\psi_{\mathrm{r}}(s)$ is the path heading at that point, $\mathbf{n}_{\mathrm{r}}(s)$ is the unit normal obtained by rotating the path tangent counterclockwise by $90^\circ$, and $\psi_{\mathrm{e}}$ is wrapped to $(-\pi, \pi]$. Their time derivatives along the trajectories of~\eqref{eq:kinematics_combined} are
\begin{equation}
\label{eq:error_dynamics}
\dot{d} = v \sin \psi_{\mathrm{e}}, \quad \dot{\psi}_e = \frac{v}{L} \tan \delta - \frac{\kappa_{\mathrm{r}}(s)\, v \cos \psi_{\mathrm{e}}}{1 - \kappa_{\mathrm{r}}(s)\, d},
\end{equation}
which are well defined while $|d\,\kappa_{\mathrm{r}}(s)| < 1$. This condition holds on all paths considered, because the lateral offset is kept within $3\,\mathrm{m}$.

Each of the $N_{\mathrm{o}}$ static obstacles is a disc of radius $\rho_j$ centered at a known position $\mathbf{p}_j$. The clearance of the reference point $\mathbf{p}$ from obstacle $j$ defines the barrier function
\begin{equation}
\label{eq:safety_constraint}
h_j(\mathbf{x}) = \| \mathbf{p} - \mathbf{p}_j \| - d_{\mathrm{safe}} - \rho_j ,
\end{equation}
where the margin $d_{\mathrm{safe}}$ is the radius of a disc around the reference point that contains the whole vehicle body. In the safe set $\mathcal{C}_{\mathrm{safe}}$, where all barrier functions are nonnegative, the body therefore does not touch any obstacle.

The controller is a policy $\pi$ that outputs the steering rate, while the acceleration comes from a speed controller shared by all methods. The problem is to find
\begin{equation}
\label{eq:problem}
\begin{aligned}
\pi^{*} = \arg\min_{\pi}\ & \mathbb{E}\Big[\sum_{t} c\big(d(t), \psi_{\mathrm{e}}(t), \omega(t)\big)\Big] \\
\mathrm{s.t.}\ \ & \mathbf{u}(t) \in \mathcal{U}, \\
& h_j(\mathbf{x}(t)) \geq 0, \quad j = 1, \ldots, N_{\mathrm{o}},
\end{aligned}
\end{equation}
where $\mathbf{o}(t)$ is the observation vector of the vehicle state and the curvature ahead, the state evolves according to~\eqref{eq:kinematics_combined} with $\omega(t) = \pi(\mathbf{o}(t))$, $c$ is a stage cost on the tracking errors and the steering effort, and the expectation is over the tracks and vehicle parameters encountered.
Two difficulties arise in solving~\eqref{eq:problem} with a learned policy. First, the objective requires the steering to start before a curve, which is possible only if the observation indicates where the curve begins and how soon it is reached. Second, the safety constraint cannot be guaranteed by training, because a penalty only discourages its violation, and therefore has to be enforced at execution. To address these difficulties, the KSP is designed as the curvature part of the observation, and a CBF filter corrects the policy output before~execution.

\begin{table}[t]
\centering
\caption{Vehicle, Training, and Safety-Filter Parameters (GAE: Generalized Advantage Estimation)}
\label{tab:vehicle_params}
\footnotesize
\setlength{\tabcolsep}{3pt}
\begin{tabular}{@{}lr@{\hspace{9pt}}lr@{}}
\toprule
\multicolumn{4}{@{}l}{\textbf{Vehicle (simulation study)}} \\
Mass $m$ & $1873\,\mathrm{kg}$ & Wheelbase $L$ & $2.70\,\mathrm{m}$ \\
Front axle $l_f$ & $1.23\,\mathrm{m}$ & Rear axle $l_r$ & $1.47\,\mathrm{m}$ \\
Yaw inertia $I_{zz}$ & $4175\,\mathrm{kg\,m^2}$ & Tire friction $\mu$ & $1.0$ \\
Stiffness $C_f$ [N/rad] & $1.2 \times 10^5$ & Stiffness $C_r$ [N/rad] & $1.4 \times 10^5$ \\
Pacejka $B$, $C$ & $10$, $1.3$ & Max.\ steering $\delta_{\max}$ & $35^\circ$ \\
Steering rate $\omega_{\max}$ & $0.5\,\mathrm{rad/s}$ & Accel.\ $[a_{\min}, a_{\max}]$ & $[-3, 2]\,\mathrm{m/s^2}$ \\
\midrule
\multicolumn{4}{@{}l}{\textbf{KSP encoding}} \\
Horizon $T_{\mathrm{h}}$ & $3\,\mathrm{s}$ & Window $\ell(v)$ & $8$--$35\,\mathrm{m}$ \\
Nodes $N_{\mathrm{w}}$ & $50$ & Modes $K$ & $5$ \\
Node warping $\beta$ & $1.5$ & Kernel bandwidth $\eta$ & $2$ nodes \\
\midrule
\multicolumn{4}{@{}l}{\textbf{PPO training}} \\
Total steps & $5 \times 10^5$ & Seeds & $5$ \\
Hidden layers & $2 \times 256$ & Control rate (sim.) & $20\,\mathrm{Hz}$ \\
Discount, GAE & $0.99$, $0.95$ & Clip ratio & $0.2$ \\
Learning rate & $3 \times 10^{-4}$ & Batch, entropy coef. & $2048$, $0.01$ \\
\midrule
\multicolumn{4}{@{}l}{\textbf{Reward, speed controller, and safety filter}} \\
Reward $\sigma_d$, $\sigma_\psi$ & $0.3\,\mathrm{m}$, $0.2\,\mathrm{rad}$ & Weights $w_\omega$, $w_{\mathrm{c}}$ & $0.1$, $100$ \\
Speed gains $k_{\mathrm{P}}$, $k_{\mathrm{I}}$ & $1.0$, $0.3$ & Safety margin $d_{\mathrm{safe}}$ & $2.65\,\mathrm{m}$ \\
CBF gains $\alpha_1$, $\alpha_2$ & $2.0$, $1.0$ & QP weights $w_\delta$, $w_\varsigma$ & $300$, $10^4$ \\
\bottomrule
\end{tabular}
\end{table}

\section{Proposed Framework}
\label{sec:method}

\label{subsec:vehicle_model}The framework is illustrated in Fig.~\ref{fig:intro}. The KSP first encodes the curvature of the path ahead into a few coefficients. The PPO policy then maps these coefficients and the tracking errors to a steering rate. Finally, the safety filter corrects this steering rate and the acceleration from the speed controller when an obstacle is close, and the filtered input is applied to the vehicle.

\subsection{Kinematic Spectral Preview}
\label{subsec:spectral_embedding}

What the road ahead demands of the steering depends on the geometry and on how fast the vehicle reaches it. The KSP therefore samples the road over a time window and encodes the samples by a few low-frequency graph Fourier coefficients. At arc-length position $s(t)$ and speed $v(t)$, the preview window covers the path from $s(t)$ to $s(t)+\ell(v)$. Its length $\ell(v)$ is the distance traveled within a horizon $T_{\mathrm{h}}$, limited to the range from $\ell_{\min}$ to $\ell_{\max}$,
\begin{equation}
\label{eq:preview_length}
\ell(v) = \min\!\left(\max\left(v T_{\mathrm{h}},\, \ell_{\min}\right),\, \ell_{\max}\right).
\end{equation}
Between the two limits, a corner therefore enters the window $T_{\mathrm{h}}$ before the vehicle reaches it at constant speed. The window is sampled at $N_{\mathrm{w}}$ nodes placed at
\begin{equation}
\label{eq:node_warping}
s_i = s(t) + \ell(v)\,\tau_i^{\beta}, \qquad i = 1, \ldots, N_{\mathrm{w}},
\end{equation}
where $\tau_i = (i-1)/(N_{\mathrm{w}}-1)$ is the normalized node index and the exponent $\beta > 1$ places the nodes densely near the vehicle, where the curvature onset must be resolved, and sparsely far ahead, where only the overall bend matters.

The nodes form an undirected graph $\mathcal{G}$ with Gaussian edge weights $w_{ij} = \exp\left(-(i-j)^2/\eta^2\right)$ of bandwidth $\eta$ for $i \neq j$ and $w_{ii} = 0$, collected in $\mathbf{W}$. Its normalized Laplacian is
\begin{equation}
\label{eq:laplacian}
\mathbf{L} = \mathbf{I} - \mathbf{D}^{-1/2} \mathbf{W} \mathbf{D}^{-1/2} = \boldsymbol{\Phi} \boldsymbol{\Lambda} \boldsymbol{\Phi}^\top,
\end{equation}
where $\mathbf{D} = \operatorname{diag}(\mathbf{W}\mathbf{1})$ is the degree matrix and the orthonormal eigenvectors $\boldsymbol{\phi}_k$ in $\boldsymbol{\Phi}$ are ordered by the eigenvalues $0 = \lambda_1 \leq \cdots \leq \lambda_{N_{\mathrm{w}}}$ in $\boldsymbol{\Lambda}$, that is, by graph frequency. The edge weights do not depend on the path, so $\boldsymbol{\Phi}$ is computed once offline. The sign of each eigenvector is fixed to match the cosine of the same order.

\begin{figure}[t]
    \centering
    \includegraphics[width=\linewidth]{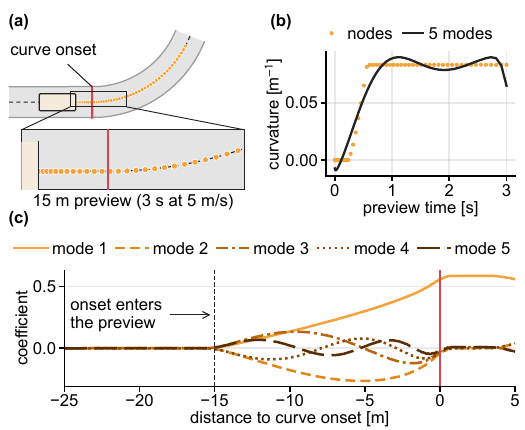}
    \caption{The KSP on the right-angle track at $5\,\mathrm{m/s}$. (a)~Preview $2\,\mathrm{m}$ before the curve onset, covering $15\,\mathrm{m}$ of path in $3\,\mathrm{s}$ at nodes placed densely near the vehicle. The inset enlarges the first meters around the onset. (b)~Curvature on the nodes and its reconstruction from the five lowest graph Fourier coefficients. (c)~The five coefficients as the vehicle approaches the onset. They start to change when the onset enters the preview, $3\,\mathrm{s}$ before the vehicle reaches it.}
    \label{fig:ksp_illustration}
\end{figure}

The KSP keeps only the low-frequency part of the previewed curvature. The curvature sampled at the warped nodes, ${\boldsymbol{\kappa} = [\kappa_{\mathrm{r}}(s_1), \ldots, \kappa_{\mathrm{r}}(s_{N_{\mathrm{w}}})]^\top \in \mathbb{R}^{N_{\mathrm{w}}}}$, is a signal on $\mathcal{G}$, and its first $K$ graph Fourier coefficients form the KSP,
\begin{equation}
\label{eq:spectral_embedding}
\mathbf{z} = \left[ \boldsymbol{\phi}_1, \boldsymbol{\phi}_2, \ldots, \boldsymbol{\phi}_K \right]^\top \boldsymbol{\kappa} \in \mathbb{R}^{K},
\end{equation}
which keeps the zero-frequency mode, a degree-weighted average of the curvature, and $K-1$ further low-frequency modes. The KSP parameters are listed in Table~\ref{tab:vehicle_params}. Fig.~\ref{fig:ksp_illustration} shows the KSP on the right-angle track. The nodes in Fig.~\ref{fig:ksp_illustration}(a) are dense near the vehicle, and the five modes in Fig.~\ref{fig:ksp_illustration}(b) retain the rise of the curvature while smoothing its step. The coefficients in Fig.~\ref{fig:ksp_illustration}(c) start to change as soon as the curve onset enters the preview, $3\,\mathrm{s}$ before the vehicle reaches it.

Compared with a fixed-length window, the KSP has three advantages. The time-parameterized window lets one setting cover every speed, the warped nodes concentrate the resolution where the steering has to react, and the truncated basis passes the shape of the road to the policy while filtering out~its~fine~detail.

\subsection{PPO Policy Learning}
\label{subsec:ppo_policy}

The observation vector $\mathbf{o}$ defined after~\eqref{eq:problem} is specified as
\begin{equation}
\label{eq:state_vector}
\mathbf{o} = \left[ d, \psi_{\mathrm{e}}, \dot{d}, \dot{\psi}_e, v, \delta, \mathbf{z}^\top \right]^\top \in \mathbb{R}^{6+K},
\end{equation}
which contains the errors of~\eqref{eq:frenet_error}, their rates from~\eqref{eq:error_dynamics}, the speed, the steering angle, and the KSP, each standardized by a fixed scale. At each control step $k$, the policy outputs the nominal steering rate $\omega_{\mathrm{RL}}(k) = \pi(\mathbf{o}(k)) \in [-\omega_{\max}, \omega_{\max}]$. The nominal acceleration is regulated by a proportional--integral (PI) controller with anti-windup:
\begin{equation}
\label{eq:speed_loop}
a_{\mathrm{nom}} = k_{\mathrm{P}} (v_{\mathrm{ref}} - v) + k_{\mathrm{I}} \int (v_{\mathrm{ref}} - v)\,\mathrm{d}t,
\end{equation}
where $k_{\mathrm{P}}$ and $k_{\mathrm{I}}$ are the controller gains and $v_{\mathrm{ref}}$ is the reference speed. The nominal acceleration $a_{\mathrm{nom}}$ is saturated to $[a_{\min}, a_{\max}]$. All methods use this PI speed controller, so that they are compared at the same speed. The nominal input $\mathbf{u}_{\mathrm{nom}}(k) = [a_{\mathrm{nom}}(k), \omega_{\mathrm{RL}}(k)]^\top$ is then passed to the safety filter, which may modify both entries.

The stage cost in~\eqref{eq:problem} and the reward are specified at each control step $k$ as
\begin{equation}
\label{eq:reward_function}
\begin{aligned}
c(k) &{}= -\exp\!\left(-\frac{d(k)^2}{\sigma_d^2} - \frac{\psi_{\mathrm{e}}(k)^2}{\sigma_\psi^2}\right) + w_\omega\,\tilde{\omega}(k)^2, \\
r(k) &{}= -c(k) - w_{\mathrm{c}}\,\mathbb{I}_{\{h(\mathbf{x}(k)) < 0\}},
\end{aligned}
\end{equation}
where the first term of $c$ is bounded and favors small tracking errors, the second penalizes the steering effort through the normalized nominal steering rate $\tilde{\omega} = \omega_{\mathrm{RL}}/\omega_{\max}$, and the last term of $r$ penalizes a violation of the safety constraint, with $h = \min_j h_j$ and the indicator $\mathbb{I}_{\{\cdot\}}$ equal to one when its condition holds. The reward parameters are listed in Table~\ref{tab:vehicle_params}. The tracking term of $r$ is positive at every step, so the policy is not rewarded for ending an episode early. Episodes terminate with a penalty of $200$ when the lateral offset exceeds $3\,\mathrm{m}$ or a collision occurs.

The actor and critic networks are separate multilayer perceptrons with two hidden layers of 256 rectified linear units each, and the actor outputs the mean of a Gaussian with a learned, state-independent standard deviation. Training uses the clipped surrogate objective of PPO~\cite{Schulman2017_PPO} with generalized advantage estimation (GAE), and the PPO hyperparameters are listed in Table~\ref{tab:vehicle_params}. Each episode samples a training track, a start pose, and randomized vehicle parameters, namely the mass within $\pm 10\%$, the friction coefficient within $[0.7, 1.0]$, and the cornering stiffness by $\pm 15\%$. The filter described next is active during training, and the policy gradient uses the sampled action while the environment executes the filtered input.

\subsection{HOCBF-QP Safety Filter}
\label{subsec:cbf_safety}

Since the policy has no knowledge of the obstacles, safety is enforced by a CBF filter~\cite{Ames2019_CBFQP} between the nominal input and the vehicle. Under~\eqref{eq:kinematics_combined}, the steering angle enters the second derivative of $h_j$, whereas the steering rate enters only the third. The filter therefore uses the steering angle as its input, so that $h_j$ has relative degree two, and assumes that the commanded angle is reached within one control period $\Delta t$. The filter then imposes the high-order CBF (HOCBF) condition of~\cite{Xiao2021_HOCBF},
\begin{equation}
\label{eq:hocbf_condition}
\ddot h_j + \alpha_1 \dot h_j + \alpha_2 h_j \geq 0, \qquad j = 1, \ldots, N_{\mathrm{o}},
\end{equation}
where the gains $\alpha_1$ in 1/s and $\alpha_2$ in 1/s$^2$ are chosen so that the characteristic polynomial $\nu^2 + \alpha_1 \nu + \alpha_2$ has real non-positive roots $-\gamma_1$ and $-\gamma_2$, that is, $\alpha_1^2 \geq 4\alpha_2$.

By the chain rule and the model~\eqref{eq:kinematics_combined}, the first and second time derivatives of $h_j$ are
\begin{equation}
\label{eq:lie_derivatives}
\begin{aligned}
\dot h_j &= v\, \chi_j, \\
\ddot h_j &= \chi_j\, a + \frac{v^2}{L}\, \chi_j^{\perp} \tan\delta + \frac{v^2}{q_j}\left(1 - \chi_j^2\right),
\end{aligned}
\end{equation}
where $q_j = \|\mathbf{p} - \mathbf{p}_j\|$, and $\chi_j$ and $\chi_j^{\perp}$ are the components of $(\mathbf{p} - \mathbf{p}_j)/q_j$ along the heading and its left normal. The filter decides the acceleration $a$ and the commanded steering angle $\delta_{\mathrm{c}}$, collected in $\tilde{\mathbf{u}} = [a, \delta_{\mathrm{c}}]^\top$. The policy's steering rate gives the target angle $\delta_{\mathrm{RL}}(k) = \delta(k) + \omega_{\mathrm{RL}}(k)\,\Delta t$. The filter solves the QP
\begin{equation}
\label{eq:qp_filter}
\begin{aligned}
\min_{a,\,\delta_{\mathrm{c}},\,\varsigma}\ \ & (a - a_{\mathrm{nom}})^2 + w_\delta\, (\delta_{\mathrm{c}} - \delta_{\mathrm{RL}})^2 + w_\varsigma\, \varsigma^2 \\
\mathrm{s.t.}\ \ & \mathbf{A}_{j}\, \tilde{\mathbf{u}} + b_{j} + \varsigma \geq 0, \quad j = 1, \ldots, N_{\mathrm{o}}, \\
& \varsigma \geq 0, \\
& a_{\min} \leq a \leq a_{\max}, \\
& |\delta_{\mathrm{c}}| \leq \delta_{\max}, \\
& |\delta_{\mathrm{c}} - \delta(k)| \leq \omega_{\max}\Delta t,
\end{aligned}
\end{equation}
where the first constraint is the HOCBF condition~\eqref{eq:hocbf_condition}, which becomes affine in $\tilde{\mathbf{u}}$ after $\tan\delta_{\mathrm{c}}$ is linearized around $\delta(k)$, and $\varsigma$ is a slack shared by these constraints. The row vector $\mathbf{A}_j \in \mathbb{R}^{1 \times 2}$ and the scalar $b_j$ are evaluated at $\mathbf{x}(k)$ and collect the coefficients and the remaining terms of~\eqref{eq:lie_derivatives} together with $\alpha_1 \dot h_j + \alpha_2 h_j$. The other constraints are the acceleration limits, the steering-angle limit, and the steering-rate limit over one control period. The solution is executed as $a^*(k)$ and $\omega^*(k) = (\delta_{\mathrm{c}}^* - \delta(k))/\Delta t$. The weight $w_\delta$ makes a steering correction much more expensive than a braking one, so the QP resolves most conflicts by braking. Only obstacles within an activation radius enter the QP, and the slack keeps it feasible when the condition conflicts with the actuator limits.

The safety-filter parameters are listed in Table~\ref{tab:vehicle_params}. With $w_\delta = 300$, a steering correction of $0.025\,\mathrm{rad}$ costs as much as a braking correction of $0.43\,\mathrm{m/s^2}$. The activation radius of $20\,\mathrm{m}$ lies well beyond the stopping distance of about $4\,\mathrm{m}$ at $5\,\mathrm{m/s}$. The QP is solved with OSQP~\cite{Stellato2020_OSQP}.

The following lemma states the safety guaranteed by the HOCBF condition~\eqref{eq:hocbf_condition}.

\begin{lemma}[Forward Invariance]
\label{thm:forward_invariance}
Let the design model above be driven by an input that satisfies~\eqref{eq:hocbf_condition} for all $t \geq 0$, and let $-\gamma_1$, $-\gamma_2$ be the real roots of $\nu^2 + \alpha_1 \nu + \alpha_2$, $\gamma_1 \geq \gamma_2 \geq 0$. If the initial state satisfies $h_j(\mathbf{x}(0)) \geq 0$ and $\dot h_j(\mathbf{x}(0)) + \gamma_1 h_j(\mathbf{x}(0)) \geq 0$ for every $j$, then $h_j(\mathbf{x}(t)) \geq 0$ for all $t \geq 0$ and every $j$, that is, $\mathbf{x}(t) \in \mathcal{C}_{\mathrm{safe}}$.
\end{lemma}

\begin{proof}
Fix an obstacle index $j$ and write $h = h_j$. By assumption, the input satisfies~\eqref{eq:hocbf_condition}, which factorizes as
\begin{equation}
\label{eq:proof_factor}
\dot\xi(t) + \gamma_2\, \xi(t) \geq 0, \qquad \xi(t) \triangleq \dot h(t) + \gamma_1\, h(t),
\end{equation}
since $\gamma_1 + \gamma_2 = \alpha_1$ and $\gamma_1 \gamma_2 = \alpha_2$. The scalar differential inequality~\eqref{eq:proof_factor} implies $\xi(t) \geq \xi(0)\, e^{-\gamma_2 t}$ for all $t \geq 0$ by the comparison lemma~\cite{Khalil2002_NonlinearSystems}, and $\xi(0) \geq 0$ by assumption, so $\xi(t) \geq 0$. The same argument applied to $\dot h + \gamma_1 h = \xi \geq 0$ gives $h(t) \geq h(0)\, e^{-\gamma_1 t} \geq 0$ for all $t \geq 0$. As $j$ was arbitrary, $\mathbf{x}(t) \in \mathcal{C}_{\mathrm{safe}}$. For the values $\alpha_1 = 2$, $\alpha_2 = 1$ used in this paper, $\gamma_1 = \gamma_2 = 1$.
\end{proof}

\textit{Remark 1:} The QP imposes~\eqref{eq:hocbf_condition} at the control instants with $\tan\delta$ linearized, and the margin covers this approximation and the model mismatch. An obstacle enters the QP at $20\,\mathrm{m}$ with a barrier value of about $17\,\mathrm{m}$, so the second initial condition of Lemma~\ref{thm:forward_invariance} holds below about $17\,\mathrm{m/s}$, above all tested speeds. In the simulations, the slack stayed below $4 \times 10^{-4}\,\mathrm{m/s^2}$ and the solver never failed.

\section{Simulation Studies}
\label{sec:simulation}
The simulations evaluate the tracking accuracy, the design choices of the KSP, the safety filter, and the robustness to~perturbations.

\subsection{Simulation Setup}
\label{subsec:sim_setup}

All simulations use a single-track model with Pacejka lateral tire forces, whose nominal parameters describe a compact passenger vehicle. The model is integrated by a fourth-order Runge--Kutta scheme at $5\,\mathrm{ms}$ and sampled by the controllers at $20\,\mathrm{Hz}$, with the inputs saturated at the vehicle limits in Table~\ref{tab:vehicle_params}, and it blends into the kinematic bicycle below $1\,\mathrm{m/s}$. The reference speed is $5\,\mathrm{m/s}$ unless stated otherwise. The simulator is a purpose-built Python 3.11 environment with a Gymnasium 1.4 interface. The policies are trained with Stable-Baselines3 2.9 on PyTorch 2.14, the nonlinear MPC (NMPC) baseline is solved with CasADi 3.8 and IPOPT, and the QP is solved with OSQP 1.1. All methods share one code base and are driven through the same model, actuator limits, and control interface. Training one policy takes about $26\,\mathrm{min}$ per seed on an Intel Core i7-13700F CPU.

\begin{figure}[t]
    \centering
    \includegraphics[width=\linewidth]{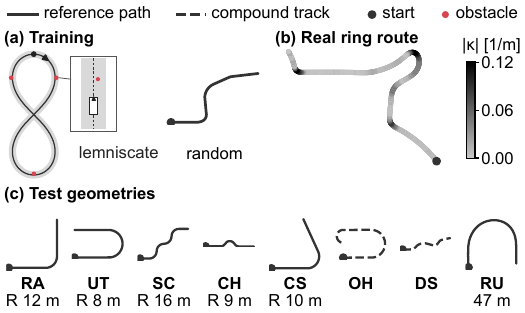}
    \caption{Tracks of the simulation study. (a)~Training tracks, the lemniscate with three obstacles, with the start and the driving direction marked, and one draw of the random tracks. The grey band is the $3\,\mathrm{m}$ corridor, the obstacle markers are enlarged, and the inset shows the corridor, one obstacle, and the vehicle to scale. (b)~The real ring route (RC), shaded by curvature magnitude. (c)~Test geometries with their codes, namely right angle (RA), U-turn (UT), S-curve (SC), chicane (CH), curvature step (CS), the compound oval hairpin (OH) and double S (DS), and the real U-turn reference (RU).}
    \label{fig:simulation_env}
\end{figure}

The training and test tracks are disjoint, as shown in Fig.~\ref{fig:simulation_env}. Training uses the lemniscate with three static obstacles $1.0\,\mathrm{m}$ off the centerline and randomly composed tracks of straight and circular segments with radii of $8$ to $30\,\mathrm{m}$, regenerated at every episode, as shown in Fig.~\ref{fig:simulation_env}(a). Testing uses five non-smooth geometries, two compound tracks that join arcs of different radii, and the reference paths of the two road-test routes, as shown in Fig.~\ref{fig:simulation_env}(b) and (c).

Three groups of baselines are compared. The first comprises Pure Pursuit~\cite{Coulter1992_PurePursuit} with a look-ahead of $0.3v + 1.0\,\mathrm{m}$, Stanley~\cite{Thrun2006_Stanley} with a cross-track gain of $5.0$ and a softening constant of $0.5$, and NMPC on the kinematic bicycle in Frenet coordinates. The NMPC is solved by IPOPT~\cite{Wachter2006_IPOPT} within a $50\,\mathrm{ms}$ budget, with a $1\,\mathrm{s}$ horizon of $20$ prediction and $5$ control steps, a lateral-error weight of $20$, a steering-rate weight of $10$, and the steering-rate limit as a hard constraint. It is also reported with a $2\,\mathrm{s}$ horizon of $40$ and $10$ steps. A grid search over 90 configurations on the training tracks found settings with a lower training error, but none of them was more accurate on the test tracks, so these configurations are kept. The second group keeps the PPO training and the safety filter and replaces $\mathbf{z}$ by an alternative encoding: ten raw curvature samples of a $25\,\mathrm{m}$ window, five window statistics, degree-four polynomial coefficients, a two-layer graph convolutional network (GCN) trained end to end, the fixed-graph spectral coefficients of a $25\,\mathrm{m}$ window, and the original spectral embedding, which uses input-dependent graph weights and discards the lowest mode, the average curvature. The third group shares the KSP observation and differs only in the safety mechanism: PPO without constraint handling, PPO with a fixed cost penalty, and PPO-Lagrangian and soft actor-critic (SAC)-Lagrangian with a dual-ascent multiplier~\cite{Ray2019_Benchmarking}.

All learned methods share the network, the PPO hyperparameters in Table~\ref{tab:vehicle_params}, reward, training budget, domain randomization, speed controller, and seeds, five per configuration and three for the safe reinforcement learning baselines. Evaluation uses the deterministic policy, nominal vehicle parameters, and a fixed start pose, so the reported spread reflects the variation across seeds. Episodes terminate when the vehicle leaves the path by more than $3\,\mathrm{m}$ or collides, and they are truncated after $120\,\mathrm{s}$, at the end of the path, or after $3\,\mathrm{s}$ without motion. The completion rate is reported so that low errors obtained by stopping remain visible. A collision is declared when the $4.03\,\mathrm{m} \times 2.0\,\mathrm{m}$ body rectangle intersects an obstacle disc, checked at every $5\,\mathrm{ms}$ integration sub-step. The farthest corner of this rectangle lies $2.35\,\mathrm{m}$ from the reference point, so the filter uses $d_{\mathrm{safe}} = 2.65\,\mathrm{m}$. Accuracy is measured by the root-mean-square (RMS) and maximum lateral error, safety by the collision rate, the minimum barrier value, the minimum body clearance, and the filter intervention rate, and computational cost by the control time per step.

\subsection{Tracking Accuracy}
\label{subsec:sim_accuracy}

\begin{table}[t]
\centering
\caption{Lateral RMS Error per Track Group in Simulation (Learned Encodings: Mean $\pm$ Std Over 5 Seeds; Compl.: Completion Rate; Lowest Error per Column in Bold)}
\label{tab:sim_main}
\footnotesize
\setlength{\tabcolsep}{2.4pt}
\begin{tabular}{@{}lccccc@{}}
\toprule
 & \multicolumn{3}{c}{RMS error [m]} & Compl. & Time \\
\cmidrule(lr){2-4}
Controller & Non-smooth & Real routes & Compound & [\%] & [ms] \\
\midrule
Pure Pursuit & 0.234 & 0.174 & 0.186 & 89 & 0.03 \\
Stanley & 0.461 & 0.464 & 0.470 & 89 & 0.03 \\
NMPC, $1\,\mathrm{s}$ horizon & 0.245 & 0.158 & 0.202 & 89 & 2.17 \\
NMPC, $2\,\mathrm{s}$ horizon & 0.209 & 0.209 & 0.239 & 100 & 2.84 \\
\midrule
Original spectral & 0.252\,{\scriptsize$\pm$0.037} & 0.127\,{\scriptsize$\pm$0.091} & 0.343\,{\scriptsize$\pm$0.055} & 93 & 0.85 \\
GCN & 0.211\,{\scriptsize$\pm$0.041} & \textbf{0.044}\,{\scriptsize$\pm$0.010} & 0.261\,{\scriptsize$\pm$0.028} & 100 & 1.69 \\
Window stats. & 0.154\,{\scriptsize$\pm$0.014} & 0.050\,{\scriptsize$\pm$0.012} & 0.276\,{\scriptsize$\pm$0.134} & 100 & 0.94 \\
Polynomial & 0.158\,{\scriptsize$\pm$0.067} & 0.050\,{\scriptsize$\pm$0.020} & 0.137\,{\scriptsize$\pm$0.028} & 100 & 0.53 \\
Fixed-graph spec. & 0.144\,{\scriptsize$\pm$0.040} & 0.045\,{\scriptsize$\pm$0.014} & 0.128\,{\scriptsize$\pm$0.064} & 100 & 0.38 \\
Raw curvature & 0.127\,{\scriptsize$\pm$0.048} & 0.055\,{\scriptsize$\pm$0.015} & 0.143\,{\scriptsize$\pm$0.039} & 100 & 0.25 \\
\midrule
KSP (Ours) & \textbf{0.094}\,{\scriptsize$\pm$0.017} & 0.060\,{\scriptsize$\pm$0.027} & \textbf{0.097}\,{\scriptsize$\pm$0.043} & 100 & 0.27 \\
\bottomrule
\end{tabular}
\end{table}

\begin{figure*}[t]
    \centering
    \includegraphics[width=0.96\textwidth]{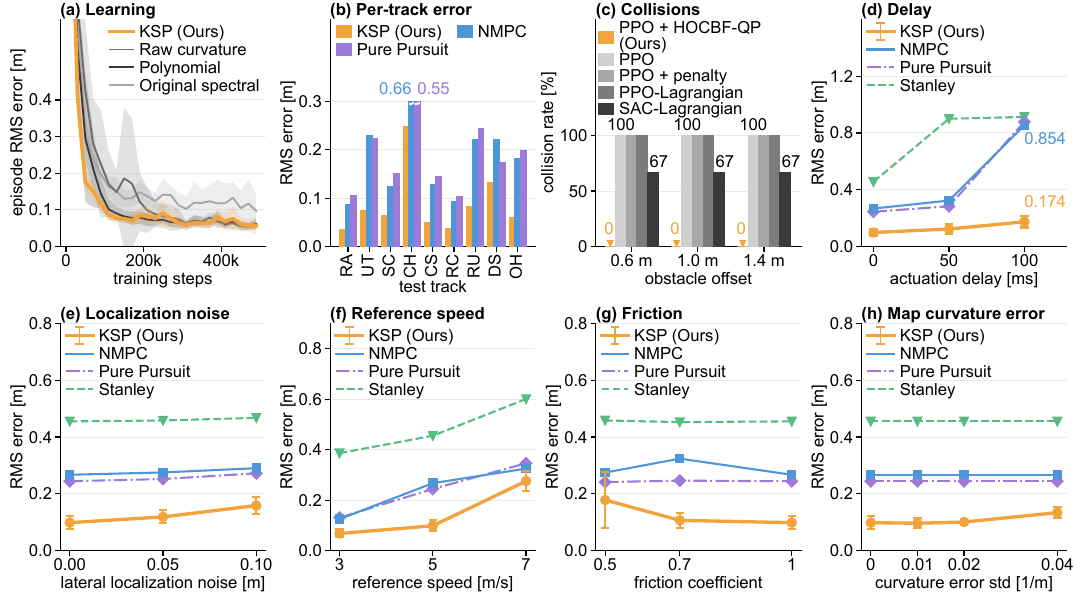}
    \caption{Simulation results. (a)~Training curves with the mean and std over 5 seeds. (b)~Per-track RMS error on the nine test tracks, labeled with the track codes of Fig.~\ref{fig:simulation_env}(c). (c)~Collision rate of the five safety mechanisms at three obstacle offsets. The proposed filter has none. (d)--(h)~Lateral RMS error versus actuation delay, localization noise, reference speed, friction, and map-curvature error. Error bars denote the std of the KSP over 5 seeds. The classical~controllers~are~deterministic.}
    \label{fig:ablation_encoding}
\end{figure*}

Table~\ref{tab:sim_main} compares the encodings and controllers on the nine test tracks. Averaged over the nine tracks with equal weight, the KSP error of $0.087 \pm 0.024\,\mathrm{m}$ is 24\% below that of the strongest conventional encoding, ten raw curvature samples with $0.114\,\mathrm{m}$, 32\% below the polynomial fit, and 64\% below the original spectral embedding. The KSP uses half the input dimension of the raw samples and completes every episode. Fig.~\ref{fig:ablation_encoding}(a) shows the training curves. The KSP policy reaches an episode error of $0.1\,\mathrm{m}$ in about half the steps of raw curvature samples and ends at the same training error, so the differences in Table~\ref{tab:sim_main} reflect generalization to the test tracks.

The advantage differs between tracks. The KSP leads the best alternative encoding by 23\%, 25\%, 15\%, and 4\% on the chicane, the compound double-S, the compound hairpin, and the U-turn, whereas the window-statistics encoding is $0.003$--$0.016\,\mathrm{m}$ better on the right angle, the S-curve, the curvature step, and the real ring route. The gain of the KSP is thus largest where the curvature changes several times within a few meters.

Against the classical controllers, the KSP is more accurate on every track. Its error is 60\% below that of NMPC on average and 40--68\% below on each track, as Fig.~\ref{fig:ablation_encoding}(b) shows, and it beats NMPC in 44 of the 45 seed--track pairs. On the chicane, Pure Pursuit, Stanley, and NMPC with the $1\,\mathrm{s}$ horizon all leave the path. The $2\,\mathrm{s}$ horizon lets NMPC complete the chicane but leaves its mean error unchanged. A $3\,\mathrm{s}$ horizon of 60 and 15 steps, equal to the preview time of the KSP, raises the NMPC error from $0.216$ to $0.276\,\mathrm{m}$ without a single solver timeout. A longer horizon therefore does not close the gap, and the KSP remains 11--75\% more accurate than NMPC~on~every~track.

\subsection{Ablation of the Representation}
\label{subsec:sim_ablation}

Table~\ref{tab:ksp_ablation} shows which design choices produce this advantage by changing one at a time. Fixing the window at $10$, $20$, or $25\,\mathrm{m}$ raises the error by 81\%, 33\%, and 35\%, whereas a fixed $15\,\mathrm{m}$ window, the length that the KSP takes at the training speed, is within 3\% of the KSP, with a 95\% confidence interval of the paired difference over seeds that includes zero. The error is thus smallest near the $15\,\mathrm{m}$ length that the $3\,\mathrm{s}$ preview selects at the training speed.

\begin{table}[t]
\centering
\caption{Ablation of the KSP, One Design Choice Changed per Row (DCT: Discrete Cosine Transform; $\Delta$: Change of the All-Tracks Error Relative to the KSP; Lowest Error in Bold)}
\label{tab:ksp_ablation}
\footnotesize
\setlength{\tabcolsep}{4pt}
\begin{tabular}{@{}llccr@{}}
\toprule
 & & \multicolumn{2}{c}{RMS error [m]} & \\
\cmidrule(lr){3-4}
Choice & Variant & All tracks & Compound & $\Delta$ \\
\midrule
\multirow{4}{*}{Window length} & $10\,\mathrm{m}$ & 0.158\,{\scriptsize$\pm$0.056} & 0.222 & +81\% \\
 & $15\,\mathrm{m}$ & 0.090\,{\scriptsize$\pm$0.025} & \textbf{0.087} & +3\% \\
 & $20\,\mathrm{m}$ & 0.116\,{\scriptsize$\pm$0.047} & 0.149 & +33\% \\
 & $25\,\mathrm{m}$ & 0.118\,{\scriptsize$\pm$0.028} & 0.164 & +35\% \\
Nodes & uniform & 0.129\,{\scriptsize$\pm$0.045} & 0.155 & +48\% \\
\multirow{2}{*}{Basis} & DCT-II & 0.121\,{\scriptsize$\pm$0.009} & 0.153 & +39\% \\
 & raw samples & 0.092\,{\scriptsize$\pm$0.015} & 0.104 & +5\% \\
Modes & ten modes & 0.188\,{\scriptsize$\pm$0.058} & 0.322 & +115\% \\
Input & + offset signal & 0.195\,{\scriptsize$\pm$0.182} & 0.237 & +124\% \\
\midrule
 & KSP (Ours) & \textbf{0.087}\,{\scriptsize$\pm$0.024} & 0.097 & -- \\
\bottomrule
\end{tabular}
\end{table}

Spacing the nodes uniformly raises the error by 48\%, replacing the graph Fourier basis by the discrete cosine transform (DCT-II) basis on the same nodes raises it by 39\%, and ten modes more than double it, so the truncation improves the accuracy in addition to reducing the input dimension.

Encoding the warped nodes by five raw curvature samples, so that the input dimension matches the KSP, changes the mean error by only $+5\%$, with a 95\% confidence interval of the paired difference that includes zero. The gain of the KSP therefore comes from the dense near-field nodes and the truncation to few coefficients, as the node and mode rows of Table~\ref{tab:ksp_ablation} show. Adding the lateral offsets of the waypoints as a second graph signal does not help, and one of five~seeds~diverges.

Retraining across speeds tests whether the time-based window keeps its accuracy when the speed varies. The policies were trained for $10^6$ steps with reference speeds drawn uniformly from $3$--$7\,\mathrm{m/s}$, once with the KSP and once each with fixed $9$, $15$, and $21\,\mathrm{m}$ windows, the KSP lengths at the three speeds, with 10 seeds for the KSP and the $15\,\mathrm{m}$ window and 5 otherwise, and evaluated on the nine test tracks at $3$, $5$, and $7\,\mathrm{m/s}$. The KSP reaches $0.088$, $0.149$, and $0.277\,\mathrm{m}$ at the three speeds, the $9\,\mathrm{m}$ window $0.116$, $0.176$, and $0.323\,\mathrm{m}$, the $15\,\mathrm{m}$ window $0.097$, $0.142$, and $0.271\,\mathrm{m}$, the $21\,\mathrm{m}$ window $0.106$, $0.127$, and $0.246\,\mathrm{m}$. These speed-randomized policies are less accurate at $5\,\mathrm{m/s}$ than the single-speed policy of Table~\ref{tab:sim_main}, so the windows are compared only with one another. Pooled over the three speeds and paired by seed, the KSP matches the $15\,\mathrm{m}$ window within 1\% and is 16\% more accurate than the $9\,\mathrm{m}$ window. At $3\,\mathrm{m/s}$, the KSP is the most accurate variant, and its paired confidence intervals against the $9$ and $21\,\mathrm{m}$ windows exclude zero, whereas the $21\,\mathrm{m}$ window is the most accurate at $5$ and $7\,\mathrm{m/s}$. Halving the training budget leaves the conclusion unchanged. The time-based window therefore keeps the accuracy of a well-chosen fixed window across speeds without retuning its length.

\begin{figure*}[t]
    \centering
    \includegraphics[width=0.96\textwidth]{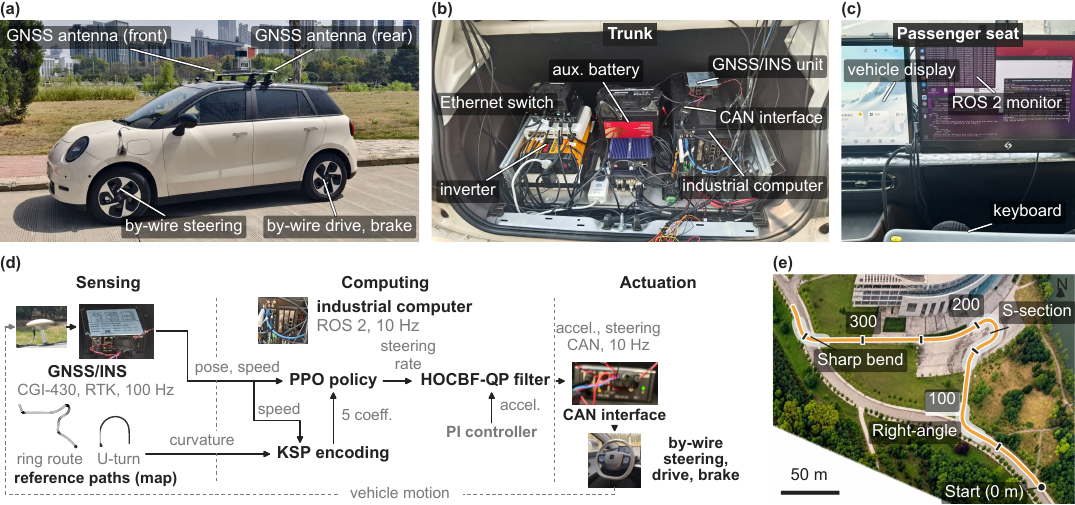}
    \caption{Experimental platform and ring route. (a)~The JAC Yiwei 3 test vehicle with the GNSS/INS antennas and the by-wire actuators. (b)~Equipment in the trunk. (c)~Operator station in the passenger seat. (d)~System architecture. The three blocks under the industrial computer run on it. (e)~Ring route with the GNSS corridor in orange, the evaluation segments shaded, and distance ticks every $50\,\mathrm{m}$.}
    \label{fig:real_platform}
\end{figure*}

\subsection{Safety Under Static Obstacles}
\label{subsec:safety_eval}

The five safety mechanisms share the KSP observation and are compared on the training lemniscate with three static obstacles at lateral offsets of $0.6$, $1.0$, and $1.4\,\mathrm{m}$. None of the policies observes the obstacles, so the baselines can learn to avoid them only through the training cost, whereas the proposed filter also enforces the barrier constraint.

With the body rectangle as the collision test, PPO, PPO with a fixed penalty, and PPO-Lagrangian collide in every episode at every offset, and SAC-Lagrangian~\cite{Haarnoja2018_SAC} collides in two thirds of the episodes, as shown in Fig.~\ref{fig:ablation_encoding}(c). A penalty paid once at the moment of collision is too sparse to shape a policy that cannot see the obstacle in advance. In contrast, the proposed method has no collision and no constraint violation. Its worst-case barrier value stays between $+0.19$ and $+0.21\,\mathrm{m}$, consistent with Lemma~\ref{thm:forward_invariance}, and the body keeps at least $0.49\,\mathrm{m}$ from every obstacle. The margin has to cover the body, because with a $1.5\,\mathrm{m}$ margin, which protects only the reference point, the body would touch the obstacle in all episodes at offsets of $0.6$ and $1.0\,\mathrm{m}$ and in 40\% of them at $1.4\,\mathrm{m}$. The policy was trained with the $1.5\,\mathrm{m}$ margin in the filter and was not retrained for the larger margin.

Two further tests use the same scenarios and seeds. In both, every episode ends in a controlled stop in front of the first obstacle. The first test lets the filter modify only one input at a time, without retraining the policy. With the steering alone, the filter avoids every collision but drives the vehicle out of the $3\,\mathrm{m}$ corridor in all fifteen episodes and needs a slack of up to $1.4\,\mathrm{m/s^2}$, which violates the premise of Lemma~\ref{thm:forward_invariance}. With the acceleration alone, it behaves like the full filter, with a maximum lateral deviation of $0.085$ against $0.070\,\mathrm{m}$. The full filter thus resolves the conflicts mainly through the acceleration and keeps the learned steering. The second test adds a delay of $50$ and $100\,\mathrm{ms}$ to the filtered commands, a mass change of $\pm 15\%$, a friction coefficient of $0.7$ and $0.5$, and the combination of $100\,\mathrm{ms}$, $+15\%$, and $0.7$. Over these eight conditions and 120 episodes, no episode collides, the body clearance stays at or above $0.49\,\mathrm{m}$, the barrier value stays at or above $+0.19\,\mathrm{m}$, the QP never becomes infeasible, and the tracking error changes by at most $0.01\,\mathrm{m}$.

\subsection{Robustness}
\label{subsec:sim_robustness}

The KSP holds its accuracy under perturbations not seen in training better than the classical controllers. The tests use the right angle, the U-turn, the chicane, and the real ring route, keep every controller unchanged, and retrain no policy, as shown in Fig.~\ref{fig:ablation_encoding}(d)--(h). An actuation delay of $100\,\mathrm{ms}$ raises the KSP error from $0.098$ to $0.174\,\mathrm{m}$ while 95\% of its episodes still complete, whereas NMPC, Pure Pursuit, and Stanley leave every track. With forward state propagation compensating the known delay, NMPC reaches $0.301\,\mathrm{m}$ and completes three of the four tracks, still 73\% above the uncompensated KSP. Under $0.1\,\mathrm{m}$ of lateral localization noise and at a friction coefficient of $0.7$ the KSP remains the most accurate controller. At a friction coefficient of $0.5$ and under the largest map-curvature error of $0.04\,\mathrm{m^{-1}}$, the raw-sample variant of Table~\ref{tab:ksp_ablation} is slightly more accurate, with $0.159$ against $0.178\,\mathrm{m}$ and $0.114$ against $0.134\,\mathrm{m}$, and both stay well below the classical controllers.

\begin{figure*}[t]
    \centering
    \includegraphics[width=0.96\textwidth]{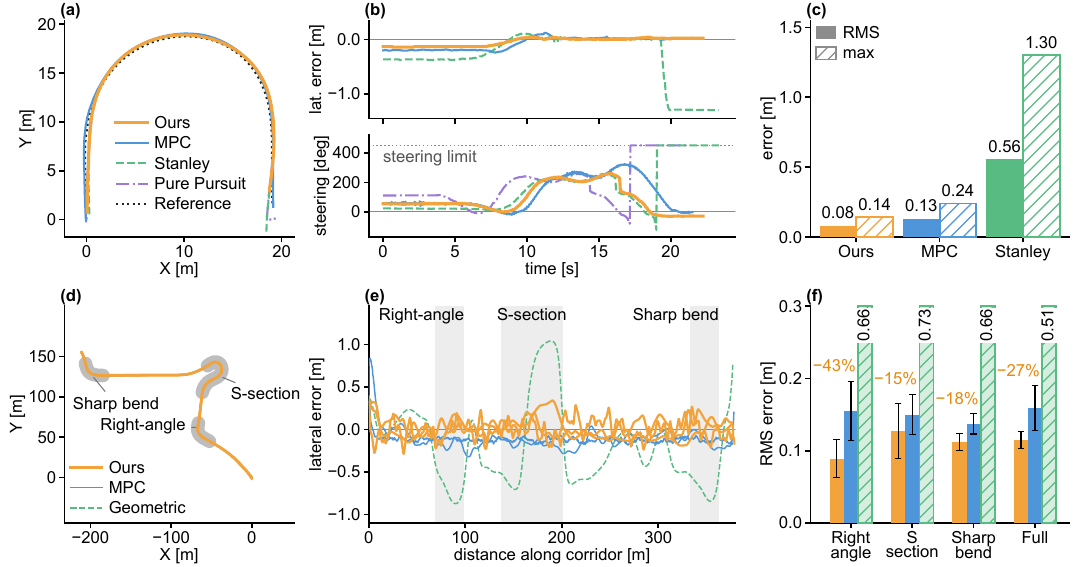}
    \caption{Real-vehicle tracking on the U-turn in the top row and the ring route in the bottom row. (a)~U-turn trajectories. (b)~Onboard lateral error and steering-wheel angle in the line styles of (a). The dotted line is the $450^\circ$ limit. (c)~RMS error as solid and maximum error as hatched bars. (d)~Ring-route runs with the evaluation segments marked. (e)~Onboard lateral error along the corridor: individual runs for Ours and MPC, single run for the geometric controller. (f)~RMS error per segment and over the full corridor with the mean and std over runs and the change of Ours against MPC. Geometric-controller bars are truncated.}
    \label{fig:real_vehicle}
\end{figure*}

\section{Real-World Experiments}
\label{sec:realworld}
The road tests examine whether the simulation-trained policy transfers to a full-scale vehicle.

\subsection{Experimental Platform and Test Scenarios}
\label{subsec:real_setup}

Experiments were performed on the drive-by-wire JAC Yiwei 3 compact electric hatchback shown in Fig.~\ref{fig:real_platform}(a). Localization comes from a CHCNAV CGI-430 unit that combines a global navigation satellite system with an inertial navigation system (GNSS/INS). In real-time kinematic (RTK) mode, it provides centimeter-level position accuracy at $100\,\mathrm{Hz}$. The controller runs under the Robot Operating System (ROS~2) on an industrial computer with an Intel Core i9 processor and an RTX 3090 graphics card and sends the acceleration and steering commands over a controller area network (CAN) bus to the drive-by-wire gateway at the $10\,\mathrm{Hz}$ control rate. The GNSS/INS unit and the industrial computer are installed in the trunk, as shown in Fig.~\ref{fig:real_platform}(b). The light detection and ranging (LiDAR) sensor, radar, and cameras on the vehicle are not used by the controller. A safety driver in the driver's seat could take over at any time by pressing the brake pedal, and an engineer at the operator station in the passenger seat, shown in Fig.~\ref{fig:real_platform}(c), could stop the control software. Fig.~\ref{fig:real_platform}(d) shows how these components form the control loop.

Two campus routes were driven at $5$--$8\,\mathrm{km/h}$ on dry cement pavement, where the preview length stays at its lower bound of $8\,\mathrm{m}$. The first is a $47\,\mathrm{m}$ U-turn with a hairpin of about $8\,\mathrm{m}$ radius. The second is the $0.4\,\mathrm{km}$ Feicuihu ring route shown in Fig.~\ref{fig:real_platform}(e), on which a right-angle turn of about $12\,\mathrm{m}$ radius, an S-section, and a sharp bend of about $8.6\,\mathrm{m}$ radius are evaluated separately, together with the $380\,\mathrm{m}$ corridor covered by every run. The KSP policy was retrained in the same simulator with the wheelbase of $2.62\,\mathrm{m}$, the mass of $1500\,\mathrm{kg}$, and the steering limit of $31^\circ$ of the test vehicle, a steering-actuator model with randomized delay, lag, and rate limit, the $10\,\mathrm{Hz}$ control period, and reference speeds drawn uniformly from $1.4$ to $4.5\,\mathrm{m/s}$. Of five seeds, the one with the lowest RMS error on the training tracks was deployed without fine-tuning.

\begin{table}[t]
\centering
\caption{Real-Vehicle Lateral Tracking Error (Ring Route: Mean $\pm$ Std Over Runs; Ours: Proposed Method; Full: Common Corridor; Geometric: Stanley on the U-Turn; $\Delta$: Change of Ours Relative to the Onboard MPC, Negative Values Favor Ours; Lowest Error per Column in Bold)}
\label{tab:real_performance}
\footnotesize
\setlength{\tabcolsep}{1.4pt}
\begin{tabular}{@{}lccccc@{}}
\toprule
 & U-turn & Right-angle & S-section & Sharp bend & Full \\
\midrule
\multicolumn{6}{@{}l}{\textbf{RMS error [m]}} \\
Geometric & 0.558 & 0.656 & 0.729 & 0.658 & 0.513 \\
MPC~\cite{Kong2015_KinematicMPC} & 0.132 & 0.155\,{\scriptsize$\pm$0.041} & 0.150\,{\scriptsize$\pm$0.028} & 0.137\,{\scriptsize$\pm$0.014} & 0.159\,{\scriptsize$\pm$0.031} \\
Ours & \textbf{0.082} & \textbf{0.089}\,{\scriptsize$\pm$0.026} & \textbf{0.127}\,{\scriptsize$\pm$0.038} & \textbf{0.112}\,{\scriptsize$\pm$0.012} & \textbf{0.115}\,{\scriptsize$\pm$0.012} \\
$\Delta$ vs.\ MPC & $-38\%$ & $-43\%$ & $-15\%$ & $-18\%$ & $-27\%$ \\
\midrule
\multicolumn{6}{@{}l}{\textbf{Maximum error [m]}} \\
Geometric & 1.300 & 0.873 & 1.042 & 0.846 & 1.042 \\
MPC~\cite{Kong2015_KinematicMPC} & 0.240 & 0.235\,{\scriptsize$\pm$0.087} & \textbf{0.233}\,{\scriptsize$\pm$0.054} & \textbf{0.201}\,{\scriptsize$\pm$0.039} & 0.596\,{\scriptsize$\pm$0.241} \\
Ours & \textbf{0.142} & \textbf{0.178}\,{\scriptsize$\pm$0.038} & 0.256\,{\scriptsize$\pm$0.061} & 0.231\,{\scriptsize$\pm$0.032} & \textbf{0.355}\,{\scriptsize$\pm$0.027} \\
$\Delta$ vs.\ MPC & $-41\%$ & $-24\%$ & $+10\%$ & $+15\%$ & $-40\%$ \\
\bottomrule
\end{tabular}
\end{table}

The comparison includes the kinematic bicycle-model MPC of~\cite{Kong2015_KinematicMPC} that is deployed in the control stack of the test vehicle, and the two geometric controllers. On the U-turn, each controller was driven once, with Stanley at a cross-track gain of $2.5$ and Pure Pursuit at a look-ahead of $0.5v + 2.0\,\mathrm{m}$ as the geometric controllers. The Pure Pursuit run has no onboard error log and appears only in the U-turn trajectory and steering plots. On the ring route, the proposed method was repeated three times, MPC twice, and the geometric controller once. The safe reinforcement learning baselines were not deployed because they offer no hard constraint and are already outperformed in simulation. All methods used the same GNSS/INS state estimate, and the MPC and geometric controllers were tuned on the test routes. Trajectories are shifted from the GNSS antenna, $0.4\,\mathrm{m}$ left of the centerline, to the control point at which the lateral errors were computed~online.

\subsection{Path Tracking Performance}
\label{subsec:real_tracking}

On the road, the proposed method has the lowest lateral RMS error on the U-turn, on each of the three ring-route segments, and over the full corridor, as Table~\ref{tab:real_performance} shows.

On the U-turn, shown in Fig.~\ref{fig:real_vehicle}(a)--(c), both geometric controllers cut the corner and stay at the $450^\circ$ steering-wheel limit at the exit of the hairpin, and the Stanley error reaches $0.558\,\mathrm{m}$ RMS. The proposed method and MPC start with launch offsets of $0.13$ and $0.20\,\mathrm{m}$. The MPC error then grows during the turn-in, whereas the error of the proposed method decays and stays within a few centimeters through the hairpin. The RMS and peak errors of the proposed method are 38\% and 41\% below those of MPC. The proposed method also steers more smoothly, as it turns in earlier than MPC and returns to straight-ahead steering without the late correction that MPC applies after the apex. The standard deviation of its steering-wheel rate is 38\% lower than that of MPC, and the 99th percentile is 59\% lower.

On the ring route the advantage holds on every segment, as Fig.~\ref{fig:real_vehicle}(d)--(f) shows. Against MPC, the proposed method lowers the RMS error by 43\% at the right-angle turn, 15\% on the S-section, 18\% at the sharp bend, and 27\% over the corridor, with the largest gain at the right-angle turn. The geometric controller stays above $0.5\,\mathrm{m}$ everywhere. In Fig.~\ref{fig:real_vehicle}(e), the MPC error carries a steady offset of $0.1$--$0.2\,\mathrm{m}$ along most of the corridor, whereas the error of the proposed method stays centered on the path, although MPC attains a slightly lower peak on the S-section and at the sharp bend.

On the onboard computer, the complete control cycle, including the preview encoding, policy inference, and the QP of the safety filter, averages $10.74\,\mathrm{ms}$ with a worst case of $16.5\,\mathrm{ms}$, below one fifth of the $100\,\mathrm{ms}$ control period. The road errors are not compared directly with Table~\ref{tab:sim_main}, because the two settings differ in the vehicle parameters, the control rate, and the speed.

\section{Conclusion}
\label{sec:conclusion}
This paper has proposed the kinematic spectral preview, which lets a learned path tracker steer at the right time, and a safety filter that keeps its commands safe without undoing the learned tracking. The method has been evaluated in simulation and validated on a full-scale drive-by-wire vehicle.

The key findings are as follows. 1)~What a learned tracker sees matters more than how much it sees. A preview sampled densely near the vehicle and truncated to a few low-frequency coefficients tracks more accurately than richer inputs, with the largest gain where the curvature changes within a few meters. This preview lowers the lateral RMS error by 24\% relative to the best conventional encoding, and the resulting tracker has a 60\% lower error on average than a tuned NMPC. 2)~Defining the preview in time rather than in distance removes the need to tune the window to the operating speed, because one setting serves all tested speeds and matches a well-chosen fixed window within 1\%, whereas a fixed window loses accuracy when its length does not suit the speed. 3)~Enforcing safety at execution, rather than through training-time constraints, prevents collisions without giving up the learned tracking, since the filter satisfies the obstacle constraint while keeping the learned steering as far as possible, and its margin covers the whole vehicle body. The filtered policy avoids all collisions, whereas the baselines with training-time constraints collide in at least two thirds of the episodes. 4)~The policy transferred from the simulator to the test vehicle and tracked both campus routes with a lateral RMS error 15--43\% below that of the onboard MPC.

Future work will extend the road tests to higher speeds and to scenes with obstacles, and will combine the safety filter with obstacle-aware planning.


\end{document}